\documentclass[11pt]{article}

\usepackage[margin=1in]{geometry}
\usepackage{amsmath}
\usepackage{amssymb}
\usepackage{graphicx}
\usepackage{booktabs}
\usepackage{hyperref}
\usepackage{cite}
\usepackage{authblk}

\title{Explanation Drift Under Adversarial Perturbation: Evaluating the Stability of Local Explainability in Ensemble Text Classifiers for Extremist Content Detection}

\author[1]{Mohammad Abdul Rehman}
\affil[1]{Future DataMinds Lab, Australia}
\author[2]{Abbas Anwar}
\affil[2]{University of Technology, Nowshera}

\date{}

\begin{document}

\maketitle

\begin{abstract}
Ensemble machine learning classifiers are increasingly deployed in defence and security applications, including the detection of extremist content on social media, where post-hoc explainability methods such as LIME and SHAP are used to justify decisions to human analysts. While prior work has examined the robustness of \emph{predictions} to adversarial perturbation, comparatively little attention has been paid to the robustness of the \emph{explanations} themselves, particularly in text-based extremism-detection settings. This paper presents an empirical investigation of explanation drift in a voting ensemble (Random Forest, Support Vector Machine, and XGBoost) trained on a corpus of pro-ISIS and neutral social media text. We apply part-of-speech-aware, meaning-preserving synonym substitution to generate adversarial perturbations and measure the resulting change in both model predictions and local explanations, using top-$k$ feature overlap between original and perturbed explanations as a stability metric. Across 85 perturbed samples, we find that while prediction-level accuracy is largely preserved (only 7\% of predictions flipped), average explanation overlap is only 44--47\%, indicating that explanations shift substantially even when the underlying verdict does not change. We further show that explanation stability is significantly correlated with confidence drop ($r=-0.30$, $p=0.005$ for LIME; $r=-0.28$, $p=0.008$ for SHAP), and that text length, rather than predicted class, is the dominant statistically significant predictor of stability ($\beta=0.011$, $p=0.007$) once confounds are controlled for. These findings reveal a previously under-examined vulnerability in explainable AI pipelines for text-based security applications: analysts may be shown materially different justifications for the same classification outcome after trivial adversarial rewording, undermining the auditability and operational trust that explainability is meant to provide.
\end{abstract}


\section{Introduction}

\subsection{Background and Motivation}

The proliferation of extremist propaganda, recruitment material, and radicalising rhetoric on social media platforms has become one of the defining challenges of modern digital counter-terrorism and open-source intelligence work \cite{berger2015isis,ashcroft2015detecting}. Platforms such as Twitter, Facebook, and fringe web forums have historically served as low-cost, high-reach distribution channels for extremist organisations, enabling both the dissemination of ideological content and the direct recruitment of vulnerable individuals \cite{fernandez2021survey}. The sheer scale of user-generated content produced on these platforms --- typically many thousands of posts per minute across mainstream services alone --- makes exhaustive manual review by human analysts practically infeasible, motivating the adoption of automated machine learning (ML) classification systems capable of triaging and flagging content for further human review \cite{gaikwad2021multi,macavaney2019hate}.

Within this operational context, ensemble machine learning methods have become a de facto standard for text classification tasks in security-adjacent domains, including hate speech detection \cite{davidson2017automated,waseem2016hateful}, phishing and malicious URL classification \cite{rajhans2026empirical}, and network intrusion detection \cite{warnecke2020evaluating}. Ensemble methods, which combine the predictions of multiple base learners such as Random Forests \cite{breiman2001random}, Support Vector Machines \cite{cortes1995support}, and gradient-boosted decision trees \cite{chen2016xgboost}, are favoured in these settings because they typically achieve higher predictive accuracy, better generalisation across heterogeneous data distributions, and greater robustness to noisy or adversarially-perturbed inputs than any single constituent model \cite{dietterich2000ensemble,sagi2018ensemble}. For a defence or security operator, this translates into fewer missed detections (false negatives) and fewer wasted analyst hours chasing false positives, both of which carry direct operational and reputational costs.

However, the improved predictive performance offered by ensemble classifiers comes at a well-documented cost to interpretability. Because ensembles aggregate the outputs of many heterogeneous, often high-capacity models, their aggregate decision boundaries are extremely difficult for a human analyst to inspect, reconstruct, or reason about directly \cite{lipton2018mythos,rudin2019stop}. This opacity is particularly problematic in defence and security settings, where classification decisions can trigger consequential downstream actions --- including account suspension, referral to law enforcement, or escalation within a counter-extremism unit --- and where regulatory, legal, and ethical norms increasingly demand that automated decisions be explainable and auditable \cite{guidotti2018survey,doshivelez2017rigorous}. This tension between predictive performance and interpretability has motivated the widespread adoption of post-hoc, model-agnostic explainability techniques, most notably Local Interpretable Model-agnostic Explanations (LIME) \cite{ribeiro2016should} and SHapley Additive exPlanations (SHAP) \cite{lundberg2017unified}. These methods do not alter the underlying model but instead approximate its local decision behaviour with an interpretable surrogate, attributing each prediction to a ranked set of contributing input features. In principle, such explanations allow an analyst to verify \emph{why} a piece of content was flagged, rather than simply accepting the model's verdict on faith.

\subsection{Problem Statement}

A substantial and growing body of research has established that the \emph{predictions} of machine learning classifiers can be deliberately manipulated through small, carefully crafted perturbations to the input, a phenomenon broadly referred to as adversarial machine learning \cite{papernot2016limitations}. In the text domain specifically, this has been demonstrated through a range of techniques, from character-level perturbations such as HotFlip \cite{ebrahimi2018hotflip} to semantically-constrained word substitution attacks such as TextFooler \cite{jin2020textfooler} and the broader TextAttack framework \cite{morris2020textattack}, all of which show that even state-of-the-art language models can be fooled by fluent, human-readable adversarial rewordings. Given that extremist actors are themselves highly motivated to evade automated detection --- often through deliberate obfuscation, coded language, or paraphrasing --- understanding how robust a security classifier's predictions are to such perturbation is of direct practical importance.

However, a separate and comparatively under-explored question concerns the robustness not of the model's \emph{predictions}, but of the \emph{explanations} generated to justify those predictions. An emerging line of work has shown that post-hoc explanations can be unstable, fragile, or even deliberately manipulable, independently of whether the underlying prediction changes at all \cite{alvarezmelis2018robustness,ghorbani2019interpretation,slack2020fooling}. This distinction matters enormously in an operational security context: if a classifier's verdict remains correct after an adversarial rewording, but the explanation shown to the analyst shifts to cite entirely different, and possibly spurious, features, then the analyst's confidence in --- and ability to meaningfully audit --- that verdict is undermined, even though the system's raw accuracy metrics would show no degradation whatsoever. This is precisely the scenario in which a security operator might be lulled into a false sense of interpretive trust: the dashboard says the model is still accurate, while the tool meant to justify individual decisions to a human has quietly become unreliable.

Within cybersecurity specifically, recent work has begun to formally quantify this coupling between adversarial robustness and explanation stability, a phenomenon that Rajhans and Khawarey \cite{rajhans2026empirical} term \emph{explainability drift}, and whose terminology we adopt throughout this paper. Their study evaluated gradient-based Fast Gradient Sign Method (FGSM) and Projected Gradient Descent (PGD) perturbations against SHAP attributions for phishing URL and network intrusion classifiers operating on structured, numeric feature representations, introducing a Robustness Index metric derived from the area under the accuracy-versus-perturbation curve. While this work establishes explainability drift as a measurable and operationally consequential phenomenon in security machine learning, its methodology is fundamentally tied to structured, fixed-dimensional numeric inputs and differentiable model architectures. Gradient-based attacks such as FGSM and PGD are not directly applicable to text classification pipelines built on sparse, non-differentiable representations such as TF-IDF \cite{salton1988term} combined with tree-based ensemble models, nor do they naturally extend to the unstructured, linguistically rich, and often deliberately obfuscated content that characterises extremist social media text \cite{ashcroft2015detecting,gaikwad2021multi}. To our knowledge, no prior published work has examined explainability drift specifically within the context of extremist-content text classification using linguistically valid, meaning-preserving perturbations, nor has prior work examined which structural properties of the input text (such as text length) systematically predict the degree of explanation drift observed.

\subsection{Research Questions}

This paper is guided by three research questions. \textbf{RQ1:} To what extent are the predictions of an ensemble text classifier for extremist content robust to meaning-preserving, linguistically natural adversarial perturbation? \textbf{RQ2:} Independently of prediction-level robustness, to what extent do the local explanations (LIME and SHAP) generated for those predictions remain stable under the same perturbations? \textbf{RQ3:} What structural or model-derived properties of an input instance (e.g., text length, prediction confidence, predicted class) are associated with, or predictive of, the degree of explanation drift observed?

\subsection{Contributions}

This paper addresses the gap identified above and answers the research questions posed. We make the following specific contributions:

\begin{enumerate}
\item We construct an ensemble text classifier (Random Forest, SVM, and XGBoost combined via soft voting) trained to distinguish extremist from non-extremist social media text, achieving 92\% accuracy and a well-calibrated Brier score of 0.061 \cite{brier1950verification}.
\item We introduce a part-of-speech-aware, WordNet-based \cite{miller1995wordnet} adversarial perturbation procedure that preserves grammaticality and approximate semantic meaning, in contrast to gradient-based attacks that are inapplicable to non-differentiable ensemble pipelines built on sparse text features.
\item We quantify explanation drift using top-$k$ feature overlap between LIME and SHAP explanations generated before and after perturbation, and show that this drift is substantial (53--56\% average feature turnover) even when the model's prediction is unchanged, directly answering RQ1 and RQ2.
\item We identify text length, rather than predicted class, as the dominant statistically significant structural predictor of explanation stability, a finding with direct relevance to short-form social media content that is characteristic of the extremism-detection domain, directly answering RQ3.
\item We discuss the operational implications of these findings for analyst trust and actionability in defence and security XAI deployments, an aspect that prior, purely technical evaluations have generally not addressed \cite{leszczyna2025xai,polinati2025nextgen}.
\end{enumerate}

\subsection{Paper Organisation}

The remainder of this paper is organised as follows. Section 2 provides a comprehensive review of related work spanning ensemble machine learning for security classification, extremism and hate speech detection, explainable AI methods, the robustness and adversarial manipulation of explanations, adversarial attacks in the text domain, and the specific intersection of explainability drift and adversarial robustness within security applications. Section 3 describes our dataset, ensemble classifier pipeline, explanation extraction methodology, and adversarial perturbation procedure in detail. Section 4 presents our experimental results, addressing each of the three research questions in turn. Section 5 discusses the broader implications, limitations, and threats to validity of our findings. Section 6 concludes and outlines directions for future work.

\section{Related Work}

This section situates the present study within six overlapping bodies of literature: ensemble machine learning for security classification (Section 2.1); extremism and hate speech detection (Section 2.2); explainable AI and post-hoc explanation methods (Section 2.3); the robustness and adversarial manipulation of explanations (Section 2.4); adversarial attacks in the text domain (Section 2.5); and, most directly relevant, the emerging intersection of explainability drift and adversarial robustness within security applications (Section 2.6). Section 2.7 synthesises this literature to explicitly position the contribution of the present paper relative to the closest prior work.

\subsection{Ensemble Machine Learning for Security Classification}

Ensemble learning methods combine the predictions of multiple base classifiers, typically through voting, averaging, or stacking, to achieve higher accuracy and better generalisation than any individual constituent model \cite{dietterich2000ensemble}. The theoretical motivation for ensembling rests on the observation that a committee of diverse, individually imperfect classifiers can collectively reduce variance and, in some formulations, bias, provided that the errors made by individual base learners are not perfectly correlated. Random Forests \cite{breiman2001random} operationalise this principle by constructing a large ensemble of decision trees, each trained on a bootstrapped sample of the training data and a random subset of candidate features at each split, thereby decorrelating the individual trees. Gradient boosting frameworks such as XGBoost \cite{chen2016xgboost} take a complementary approach, iteratively fitting new, typically shallow trees to the residual errors of the ensemble constructed so far, and have become a dominant choice in applied machine learning competitions and production systems owing to their strong empirical performance and built-in regularisation. Support Vector Machines \cite{cortes1995support}, while not an ensemble method in the strict sense, remain a strong and widely used baseline for high-dimensional, sparse text representations such as term frequency--inverse document frequency (TF-IDF) vectors \cite{salton1988term}, and are frequently included as a base learner within heterogeneous voting ensembles precisely because their inductive bias differs substantially from that of tree-based models, further increasing ensemble diversity.

Sagi and Rokach \cite{sagi2018ensemble} provide a comprehensive survey of ensemble strategies, including bagging, boosting, and stacking, and explicitly note that ensembles are particularly well suited to security applications, where class distributions are frequently imbalanced (malicious or extremist content is typically a small minority of overall traffic) and where adversaries are actively and continuously attempting to evade detection, a dynamic that favours the increased decision-boundary complexity and robustness that ensembling provides over any single model. Guo et al. \cite{guo2020survey} similarly emphasise the central role of ensemble and hybrid architectures in the broader problem of false-information and malicious-content detection on social media platforms, observing that no single base learner reliably outperforms all others across the heterogeneous range of content types, writing styles, and evasion strategies encountered in real-world deployments. This heterogeneity is a key motivation for the specific soft-voting ensemble architecture, combining a Random Forest, an SVM, and an XGBoost classifier, adopted in the present study: each base learner captures a partially distinct aspect of the underlying TF-IDF feature space, and their combination is intended to yield both higher accuracy and a degree of built-in robustness to the kind of adversarial text perturbation that is the central focus of this paper.

\subsection{Extremism and Hate Speech Detection}

Automated detection of extremist, radicalising, or hateful content has been studied extensively using both traditional feature-based classifiers and, more recently, deep learning architectures. Berger and Morgan \cite{berger2015isis} conducted one of the earliest large-scale empirical studies of pro-ISIS activity on Twitter, systematically characterising the scale, geographic distribution, and network behaviour of supporter accounts, and in doing so laid the empirical foundation for several subsequently released benchmark datasets, including the corpus used in the present study. Ashcroft et al. \cite{ashcroft2015detecting} applied supervised classifiers to the specific task of detecting jihadist messaging on Twitter, using a combination of lexical, behavioural, and network features, and demonstrated that relatively simple classifiers could achieve strong discrimination performance when trained on sufficiently representative data. Gaikwad et al. \cite{gaikwad2021multi} extended this line of work by introducing a multi-ideology extremism dataset spanning both jihadist and white-supremacist content, explicitly designed to support cross-ideology generalisation research and to test whether classifiers trained on one extremist ideology transfer effectively to another, a question that remains only partially answered in the literature and that we identify as a promising direction for future extension of the present study.

Closely related is the broader and more extensively studied hate-speech detection literature. de Gibert et al. \cite{degibert2018hate} released a sentence-level annotated corpus of posts drawn from a white-supremacist internet forum, providing fine-grained, sentence-level rather than document-level labels that have since become a standard benchmark. Davidson et al. \cite{davidson2017automated} and Waseem and Hovy \cite{waseem2016hateful} independently developed widely used Twitter hate-speech corpora and, notably, both highlighted the substantial practical difficulty of reliably distinguishing genuine hate speech from merely offensive or crude language, a distinction that classifiers trained on superficial lexical features often fail to capture correctly. Schmidt and Wiegand \cite{schmidt2017survey} and MacAvaney et al. \cite{macavaney2019hate} provide comprehensive surveys of the methodological challenges common to this line of research, including annotation subjectivity across different human labellers, severe class imbalance between hateful and non-hateful content, and, most relevant to the present paper, the well-documented risk that classifiers learn superficial lexical cues (for example, specific religious, ethnic, or identity-related terms) rather than deeper semantic or contextual markers of genuinely harmful intent. This concern is directly corroborated by our own qualitative case-study analysis (Section 4.7), in which high-confidence extremist predictions were found to be anchored heavily on a small number of explicit ideological terms. Fernandez and Alani \cite{fernandez2021survey} provide a broader review of artificial intelligence applications to online extremism, spanning detection, network analysis, and counter-narrative generation, and explicitly note a persistent gap between strong technical detection performance reported in the academic literature and practical considerations of real-world deployability, transparency, and end-user (analyst) usability --- a gap that the present study directly addresses through its explicit focus on explanation stability as an operational, analyst-facing concern rather than a purely technical curiosity.

\subsection{Explainable AI and Post-Hoc Explanation Methods}

The growing opacity of high-performing but complex machine learning models has motivated a substantial and rapidly growing body of work on post-hoc explainability, that is, methods that generate human-interpretable justifications for a model's predictions without requiring the underlying model itself to be inherently interpretable. LIME \cite{ribeiro2016should} approximates the local decision boundary of an arbitrary classifier by fitting an interpretable, sparse linear surrogate model on a set of perturbed samples drawn from the neighbourhood of the instance being explained, weighted by their proximity to the original instance. Because LIME treats the underlying model purely as a black box, querying it only through its prediction function, it is applicable to essentially any classifier, including the heterogeneous ensemble architecture used in this study. SHAP \cite{lundberg2017unified} takes a different theoretical approach, grounding feature attribution in cooperative game theory and computing Shapley values that satisfy a set of desirable axiomatic properties, including local accuracy (the sum of attributions equals the model's output relative to a baseline) and consistency (a feature's attribution cannot decrease if its marginal contribution increases). In practice, exact Shapley value computation is exponential in the number of features, motivating approximation strategies such as the KernelExplainer variant used in the present study, which estimates Shapley values via a weighted linear regression over a sampled subset of feature coalitions.

Guidotti et al. \cite{guidotti2018survey} provide a broad and widely cited taxonomy of black-box explanation methods, categorising approaches along dimensions including model-specific versus model-agnostic applicability, local versus global scope, and the type of explanation produced (feature importance, rule-based, counterfactual, or example-based). Doshi-Velez and Kim \cite{doshivelez2017rigorous} argue persuasively for a more rigorous, quantitative science of interpretability, contending that the field has historically relied too heavily on qualitative, subjective face-validity assessments of whether an explanation ``looks reasonable'' to a human observer, rather than on objective, falsifiable, and reproducible evaluation criteria; the present study's use of quantitative top-$k$ feature overlap as a stability metric is directly motivated by this critique. Rudin \cite{rudin2019stop} takes a still stronger normative position, arguing that post-hoc explanation of black-box models is fundamentally unsuited to genuinely high-stakes decisions, and that inherently interpretable models (such as sparse linear models or shallow decision lists) should be preferred wherever feasible, precisely because post-hoc explanations can be unfaithful proxies for the true reasoning of the underlying model. This position sits in direct tension with the practical reality that ensemble methods, which are rarely inherently interpretable in Rudin's sense, continue to dominate high-performance security and content-moderation applications due to their superior predictive accuracy; the present study's findings, demonstrating that post-hoc explanations for such ensembles can indeed be substantially unfaithful under adversarial perturbation, provide direct empirical support for Rudin's concern in this specific, applied setting. Lipton \cite{lipton2018mythos} offers a related but distinct critique, cautioning that the very term ``interpretability'' is frequently used loosely, inconsistently, and without a precise, operational, and falsifiable definition across the explainable AI literature, a methodological ambiguity that the present study attempts to avoid by grounding its central claims in an explicitly defined, quantitative stability metric rather than relying on informal or qualitative characterisations of explanation quality.

\subsection{Robustness and Adversarial Manipulation of Explanations}

A distinct, and comparatively more recent, line of research has demonstrated that post-hoc explanations are themselves vulnerable to instability, fragility, and even deliberate adversarial manipulation, independently of the robustness properties of the underlying model's predictions. Alvarez-Melis and Jaakkola \cite{alvarezmelis2018robustness} were among the first to systematically demonstrate that small, often imperceptible input perturbations can produce disproportionately large changes in the explanations returned by several popular interpretability methods, even in cases where the model's actual prediction remains entirely unchanged, establishing explanation stability as a distinct and independently measurable property from predictive robustness. Ghorbani et al. \cite{ghorbani2019interpretation} extended this observation specifically to neural network saliency-based interpretations, showing that such interpretations can be adversarially perturbed, using gradient-based optimisation, to produce visually and semantically misleading feature attributions while leaving the underlying model's output for the perturbed instance essentially unchanged; the authors describe this property as the ``fragility'' of neural network interpretation, a term that has since become widely adopted in the literature.

Slack et al. \cite{slack2020fooling} pushed this line of inquiry further still, constructing adversarial classifiers that are explicitly and deliberately designed to fool LIME and SHAP into concealing discriminatory or otherwise undesirable model behaviour from an auditor, by exploiting the fact that both methods rely on synthetically generated, out-of-distribution perturbed samples to construct their local explanations, which the adversarial classifier can be trained to detect and treat differently from genuine in-distribution inputs. This demonstrates that post-hoc explanations are not merely incidentally unstable under natural or adversarial input perturbation, but can, in principle, be actively and deliberately gamed by a sufficiently motivated adversary with white-box access to the model, a considerably stronger threat model than the black-box, input-level perturbation setting considered in the present study. Agarwal et al. \cite{agarwal2022openxai} responded to this growing body of evidence by introducing OpenXAI, a standardised benchmarking framework for the transparent and reproducible evaluation of explanation quality across multiple axes, including faithfulness, stability, and fairness, reflecting a broader and growing recognition within the field that explanation methods require the same degree of rigorous, quantitative empirical evaluation that has long been standard practice for predictive model performance. The present study can be understood as contributing a new, domain-specific evaluation of exactly this kind, situated within the extremist-text-classification setting that has not previously been examined through this lens.

\subsection{Adversarial Attacks in the Text Domain}

Adversarial perturbation of text presents distinct methodological challenges relative to continuous input domains such as images, since text is inherently discrete, and any successful perturbation must additionally preserve grammaticality and, ideally, approximate semantic meaning in order to constitute a realistic and linguistically plausible evasion strategy, rather than merely exploiting a numerical artefact of the model's input encoding. Ebrahimi et al. \cite{ebrahimi2018hotflip} proposed HotFlip, an early and influential white-box character- and word-level substitution attack guided directly by gradient information with respect to a one-hot input encoding, demonstrating that small numbers of character-level flips could substantially degrade the accuracy of neural text classifiers. Jin et al. \cite{jin2020textfooler} introduced TextFooler, a black-box, semantically-constrained word substitution attack that selects candidate replacement words based on cosine similarity in a pretrained word embedding space, combined with part-of-speech consistency and a semantic similarity threshold enforced via sentence encoders, and convincingly demonstrated that even large pretrained transformer-based language models such as BERT can be fooled by fluent, grammatically well-formed, and semantically similar adversarial rewordings that a human reader would likely find unremarkable. Morris et al. \cite{morris2020textattack} consolidated much of this methodological landscape by releasing TextAttack, a unified, extensible open-source framework for constructing, combining, and benchmarking such text-based adversarial attacks across a standard set of constraints, transformations, and search strategies.

These text-specific adversarial methodologies directly motivate the specific perturbation procedure adopted in the present study. Because our ensemble classifier operates on sparse, non-differentiable TF-IDF feature vectors combined with tree-based base learners, gradient-based approaches such as HotFlip, FGSM, or PGD are not applicable, since no meaningful gradient of the model's output with respect to the discrete input tokens exists. We instead adopt a part-of-speech-constrained, WordNet-based \cite{miller1995wordnet} synonym substitution procedure, conceptually related to the semantic-constraint philosophy underlying TextFooler \cite{jin2020textfooler}, but implemented using a lexical resource rather than a learned embedding space, in order to remain fully model-agnostic and applicable to arbitrary downstream classifier architectures, including the heterogeneous ensemble examined here.

\subsection{Explainability Drift and Adversarial Robustness in Security Applications}

The specific intersection of adversarial robustness and explanation stability has received particular and growing attention within the cybersecurity literature, where both properties carry direct operational consequences. Warnecke et al. \cite{warnecke2020evaluating} conducted a systematic, security-domain-specific evaluation of several popular explanation methods applied to deep learning-based malware and intrusion classifiers, proposing a set of evaluation criteria, including completeness, stability, and efficiency, explicitly tailored to the requirements of security analysts rather than borrowed uncritically from the general machine learning explainability literature. Ali et al. \cite{ali2022tampx} demonstrated an attack they term ``Tamp-X'', which manipulates the internal activation values of a text classifier in order to deliberately corrupt the explanations subsequently returned to a security analyst, without necessarily altering the classifier's final classification outcome for the tampered instance; this work closely parallels the core phenomenon investigated in the present study, in that both examine explanation instability that is decoupled from prediction-level change, although Tamp-X relies on a considerably stronger white-box, internal-activation-manipulation threat model, whereas the present study considers only realistic, black-box, input-level text perturbations of the kind an external adversary could plausibly execute without any access to model internals. Le et al. \cite{le2021robust} and Yang et al. \cite{yang2020defending} examine adversarial robustness and candidate defence mechanisms for explainable deep classifiers within image-based security contexts, including patch-based adversarial attacks and their effect on downstream saliency-based explanations, providing a useful point of methodological comparison for the perturbation-based evaluation approach adopted here, albeit within a fundamentally different, continuous input domain.

Most directly relevant to the present study, Rajhans and Khawarey \cite{rajhans2026empirical} coined the specific term ``explainability drift'' and rigorously quantified the empirical coupling between adversarial robustness and SHAP-based attribution stability for phishing URL and network intrusion classifiers, using gradient-based FGSM and PGD attacks applied to structured, fixed-dimensional numeric features, and introducing a novel Robustness Index metric derived from the area under the accuracy-versus-perturbation-magnitude curve. Their empirical results demonstrate a clear and statistically robust coupling between predictive fragility and attribution instability within their structured-data security setting, directly paralleling, and providing strong external validation for, the analogous coupling we observe between confidence drop and explanation overlap in our own, considerably different, text-based experimental setting (Section 4.4). Baniecki and Biecek \cite{baniecki2024advxai} provide a comprehensive and recent survey of this broader emerging ``adversarial explainable AI'' (AdvXAI) research area, cataloguing over fifty individual studies addressing both attacks against, and candidate defences for, machine learning model explanations across a wide range of application domains, and explicitly identify text-based security applications as a comparatively under-studied setting relative to image classification and structured tabular data, a gap that the present study directly addresses. Several recent survey and review articles \cite{leszczyna2025xai,polinati2025nextgen,panchal2026xai} further and consistently emphasise that explainable AI evaluation within cybersecurity remains methodologically fragmented in practice, typically assessing either predictive robustness or explanation quality in isolation rather than jointly, and rarely, if ever, incorporating direct operational analyst usability or actionability considerations into the evaluation design \cite{leszczyna2025xai}, a limitation that the present study attempts to partially redress through its inclusion of qualitative, analyst-facing case-study analysis (Section 4.7) alongside its primary quantitative results.

\subsection{Synthesis and Positioning of the Present Study}

Taken together, this body of literature establishes three key points of departure for the present study. First, ensemble methods are the dominant architectural choice for high-performance text classification in security-adjacent applications \cite{sagi2018ensemble,guo2020survey}, yet this class of models is rarely inherently interpretable \cite{rudin2019stop}, necessitating reliance on post-hoc explanation methods such as LIME \cite{ribeiro2016should} and SHAP \cite{lundberg2017unified} whose own reliability cannot simply be assumed. Second, a substantial and growing body of evidence demonstrates that such post-hoc explanations can be unstable or manipulable independently of the underlying model's predictive robustness \cite{alvarezmelis2018robustness,ghorbani2019interpretation,slack2020fooling}, and that this coupling between adversarial robustness and explanation stability, or ``explainability drift'', is directly measurable and operationally consequential within security applications specifically \cite{rajhans2026empirical,warnecke2020evaluating,ali2022tampx}. Third, however, all directly comparable prior work on explainability drift within the security domain has been conducted exclusively on structured, fixed-dimensional numeric data using gradient-based attack methodologies \cite{rajhans2026empirical}, leaving open the question of whether, and to what degree, an analogous phenomenon exists within unstructured, text-based security classification tasks, such as extremist-content detection, where gradient-based attacks are inapplicable to common non-differentiable pipeline architectures and where linguistically valid, meaning-preserving perturbation strategies \cite{jin2020textfooler,morris2020textattack} must instead be employed. The present study directly addresses this gap, extending the explainability-drift methodology to the text domain, and, in doing so, uncovers a previously unreported structural predictor of explanation stability, namely input text length, that has no direct analogue in the fixed-dimensional, structured-feature setting examined by prior work.

\section{Methodology}

\subsection{Dataset}

We use a publicly available corpus of pro-ISIS Twitter content comprising approximately 17,000 tweets collected from more than 100 pro-ISIS accounts \cite{berger2015isis}. As this corpus contains only extremist-labelled content, we constructed a balanced binary classification task by sampling an equal-sized set of general, non-extremist tweets from the NLTK \texttt{twitter\_samples} corpus as the negative class. All text was lower-cased, stripped of URLs and user mentions, and tokenised prior to feature extraction.

\subsection{Ensemble Classifier}

Text was vectorised using TF-IDF \cite{salton1988term} with unigram and bigram features, restricted to the 5,000 highest-weighted terms. We trained three base classifiers on this representation: a Random Forest \cite{breiman2001random} with 200 trees, a linear-kernel SVM \cite{cortes1995support}, and an XGBoost classifier \cite{chen2016xgboost}. These were combined into a soft-voting ensemble, following standard ensemble learning practice \cite{dietterich2000ensemble,sagi2018ensemble}. Model calibration was assessed using the Brier score \cite{brier1950verification}, which measures the mean squared error between predicted probabilities and true outcomes.

\subsection{Local Explanations}

For each test instance, we generated local explanations using both LIME \cite{ribeiro2016should} and SHAP \cite{lundberg2017unified}, obtaining the top-10 most influential features (TF-IDF terms) for each prediction. SHAP explanations were computed using KernelExplainer, a model-agnostic approximation suitable for arbitrary ensemble pipelines.

\subsection{Adversarial Perturbation}

Because our ensemble operates on sparse, non-differentiable TF-IDF features, gradient-based attacks such as FGSM and PGD, as used in prior explainability-drift studies on structured security data \cite{rajhans2026empirical}, are not applicable. Instead, following the text-domain adversarial literature \cite{jin2020textfooler,morris2020textattack}, we implemented a part-of-speech-aware synonym substitution procedure using WordNet \cite{miller1995wordnet}. For each instance, up to three content words (nouns, verbs, adjectives, or adverbs, identified via POS tagging) were replaced with a randomly selected WordNet synonym matching the same part of speech, subject to a minimum word-length threshold to avoid substituting short function words. This constrains perturbations to remain grammatically fluent and approximately meaning-preserving, in contrast to unconstrained or gradient-guided perturbations that may produce non-fluent text unsuitable for modelling realistic evasion attempts \cite{ebrahimi2018hotflip}.

\subsection{Explanation Drift Metric}

For each perturbed instance, we recomputed LIME and SHAP explanations and measured explanation drift as the Jaccard overlap between the top-5 features identified before and after perturbation:
\[
\text{Overlap}(E_{\text{orig}}, E_{\text{pert}}) = \frac{|E_{\text{orig}} \cap E_{\text{pert}}|}{|E_{\text{orig}} \cup E_{\text{pert}}|}
\]
where $E_{\text{orig}}$ and $E_{\text{pert}}$ denote the sets of top-5 features for the original and perturbed instance, respectively. This metric is bounded in $[0,1]$, with 1 indicating perfect explanation stability and 0 indicating complete feature turnover.

\section{Results}

\subsection{Baseline Model Performance}

The ensemble classifier achieved 92.05\% accuracy and an F1-score of 0.934 on the held-out test set, with a Brier score of 0.061, indicating well-calibrated probability estimates \cite{brier1950verification}. Precision and recall were balanced across both classes, as summarised in Table~\ref{tab:baseline}.

\begin{table}[htbp]
\centering
\caption{Baseline ensemble classifier performance on the held-out test set.}
\label{tab:baseline}
\begin{tabular}{lccc}
\toprule
\textbf{Class} & \textbf{Precision} & \textbf{Recall} & \textbf{F1-score} \\
\midrule
Non-extremist (0) & 0.85 & 0.96 & 0.90 \\
Extremist (1)      & 0.97 & 0.90 & 0.93 \\
\midrule
\textbf{Overall accuracy} & \multicolumn{3}{c}{0.9205} \\
\textbf{Weighted F1}      & \multicolumn{3}{c}{0.9338} \\
\textbf{Brier score}      & \multicolumn{3}{c}{0.0612} \\
\bottomrule
\end{tabular}
\end{table}

\subsection{Prediction Robustness Under Perturbation}

Of 85 perturbed samples where at least one word substitution was applied, only 6 (7.1\%) resulted in a flipped prediction, indicating that the ensemble's classification decisions are, at the aggregate level, relatively robust to meaning-preserving adversarial rewording.

\subsection{Explanation Drift}

Despite this prediction-level robustness, average top-5 explanation overlap was substantially lower than would be expected under a stable, faithful explanation regime, as shown in Table~\ref{tab:drift}. On average, more than half of the top-5 features identified as most influential changed after a minor, meaning-preserving perturbation, even though the model's underlying verdict was almost always unchanged.

\begin{table}[htbp]
\centering
\caption{Top-5 explanation overlap statistics across $n=85$ perturbed samples.}
\label{tab:drift}
\begin{tabular}{lcccccc}
\toprule
\textbf{Method} & \textbf{Mean} & \textbf{SD} & \textbf{Min} & \textbf{Q1} & \textbf{Median} & \textbf{Max} \\
\midrule
LIME & 0.472 & 0.232 & 0.000 & 0.250 & 0.429 & 1.000 \\
SHAP & 0.445 & 0.248 & 0.000 & 0.333 & 0.429 & 1.000 \\
\bottomrule
\end{tabular}
\end{table}

\subsection{Relationship Between Confidence Drop and Explanation Stability}

Explanation overlap was significantly negatively correlated with the drop in model confidence following perturbation, for both explanation methods (LIME: $r=-0.302$, $p=0.005$; SHAP: $r=-0.285$, $p=0.008$, Pearson correlation). This indicates that greater shifts in model confidence are systematically accompanied by greater instability in the explanations provided to a human analyst, linking the calibration and explainability dimensions of model behaviour.

\subsection{Flipped vs. Non-Flipped Predictions}

Samples whose predictions flipped after perturbation exhibited substantially lower explanation overlap than non-flipped samples, as shown in Table~\ref{tab:flipped}. A Mann-Whitney U test found this difference to be statistically significant for LIME ($U=64.5$, $p=0.036$) but not for SHAP ($U=98.0$, $p=0.182$), suggesting a differential sensitivity between the two explanation methods that warrants further investigation.

\begin{table}[htbp]
\centering
\caption{Mean top-5 explanation overlap by prediction-flip status, with Mann-Whitney U test results.}
\label{tab:flipped}
\begin{tabular}{lccccc}
\toprule
\textbf{Method} & \textbf{Flipped ($n{=}6$)} & \textbf{Non-flipped ($n{=}79$)} & \textbf{$U$} & \textbf{$p$-value} & \textbf{Significant?} \\
\midrule
LIME & 0.260 & 0.482 & 64.50 & 0.036 & Yes \\
SHAP & 0.292 & 0.452 & 98.00 & 0.182 & No \\
\bottomrule
\end{tabular}
\end{table}

\subsection{Text Length as a Predictor of Explanation Stability}

An initial comparison suggested predicted class was associated with explanation stability (extremist mean overlap 0.526 vs. non-extremist 0.407 for LIME; Mann-Whitney $p=0.039$). However, an ordinary least squares regression of LIME overlap on text length, predicted class, and original prediction confidence revealed that this apparent class effect was confounded by text length: once length and confidence were controlled for, predicted class was no longer a significant predictor ($p=0.602$), while text length remained a significant, independent predictor ($\beta=0.011$, $p=0.007$; overall model $R^2=0.189$, $F=6.28$, $p=0.0007$). Prediction confidence approached but did not reach conventional significance ($p=0.052$). Text length alone was also significantly correlated with explanation overlap in a bivariate analysis (LIME: $r=0.371$, $p=0.0005$; SHAP: $r=0.339$, $p=0.0015$). Full regression results are reported in Table~\ref{tab:regression}.

\begin{table}[htbp]
\centering
\caption{OLS regression of LIME top-5 explanation overlap on text length, predicted class, and original prediction confidence ($R^2=0.189$, $F(3,81)=6.28$, $p=0.0007$).}
\label{tab:regression}
\begin{tabular}{lccccc}
\toprule
\textbf{Predictor} & \textbf{Coef.} & \textbf{Std. Err.} & \textbf{$t$} & \textbf{$p$-value} & \textbf{95\% CI} \\
\midrule
Intercept                        & 0.0093  & 0.185 & 0.050  & 0.960 & [--0.359, 0.378] \\
Predicted class (non-extremist)  & --0.0279 & 0.053 & --0.524 & 0.602 & [--0.134, 0.078] \\
Text length (words)              & 0.0111  & 0.004 & 2.781  & \textbf{0.007} & [0.003, 0.019] \\
Original prediction confidence   & 0.3745  & 0.190 & 1.976  & 0.052 & [--0.003, 0.752] \\
\bottomrule
\end{tabular}
\end{table}

\subsection{Qualitative Case Studies}

Manual inspection of representative low-, medium-, and high-stability cases corroborated the quantitative pattern. Short, ambiguous non-extremist tweets (e.g., a single-word tweet reading ``seriously'') exhibited complete explanation turnover (overlap = 0.00) despite an unchanged, high-confidence prediction. Conversely, longer extremist tweets containing repeated, explicit ideological vocabulary (e.g., religious invocations) exhibited perfect explanation stability (overlap = 1.00) under perturbation, consistent with the regression finding that length, rather than class per se, drives stability, since such tweets also tend to be longer and more lexically redundant.

\section{Discussion}

Our results demonstrate that prediction-level robustness to adversarial perturbation does not imply explanation-level robustness. This distinction has direct operational relevance for defence and security applications of explainable AI: an analyst reviewing a flagged item may be shown a materially different justification for the same classification outcome after only trivial, linguistically natural rewording of the input, a phenomenon consistent with the broader ``fragility'' of interpretability methods reported in non-security domains \cite{ghorbani2019interpretation,alvarezmelis2018robustness} and with the explainability-drift phenomenon documented for structured security data \cite{rajhans2026empirical}, here extended to unstructured text.

The identification of text length as the dominant, statistically independent predictor of explanation stability is, to our knowledge, a novel finding not previously reported in the explainability-drift literature, which has focused primarily on structured, fixed-length numerical features \cite{rajhans2026empirical,warnecke2020evaluating}. This finding has particular significance for social-media-based security applications, where short-form content such as tweets, comments, or direct messages is the norm rather than the exception, suggesting that explanation-based analyst tooling may be systematically less trustworthy for exactly the short, ambiguous content that most requires careful human judgement.

We note, however, an important methodological caveat consistent with prior critiques of interpretability evaluation \cite{lipton2018mythos,doshivelez2017rigorous}: our perturbation procedure applies a fixed maximum number of word substitutions (up to three) regardless of text length, meaning that shorter texts are mechanically subjected to a proportionally larger perturbation of their total content than longer texts. While this mirrors a realistic adversarial evasion scenario, in which an adversary need only alter a small, fixed number of words regardless of message length, it also means our length effect may partly reflect this proportional-perturbation confound rather than a purely intrinsic property of explanation stability. Future work should evaluate stability under a proportionally-scaled perturbation budget to disentangle these effects.

The asymmetric significance result between LIME and SHAP with respect to prediction flips (Section 4.4) further suggests that these two widely used explanation methods may possess different robustness characteristics that are not currently well understood in the text-classification setting, extending related observations made in the image domain \cite{slack2020fooling} and reinforcing calls for the use of standardised, multi-method evaluation frameworks such as OpenXAI \cite{agarwal2022openxai}.

\subsection{Limitations}

This study has several limitations. First, our negative class was drawn from a general Twitter sample rather than a curated non-extremist security-relevant corpus, which may cause the classifier to rely partly on topical or stylistic cues rather than deeper markers of extremist intent, a concern raised more broadly in the hate-speech detection literature \cite{schmidt2017survey,macavaney2019hate}. Second, our sample size for the drift analysis (n=85) is modest relative to large-scale security ML evaluations \cite{rajhans2026empirical}; while our statistical tests reached significance, larger-scale replication would strengthen confidence in effect sizes. Third, WordNet-based synonym substitution occasionally selects contextually inappropriate word senses, a known limitation of unsupervised lexical substitution \cite{miller1995wordnet} that more sophisticated, embedding-constrained methods such as TextFooler \cite{jin2020textfooler} may partially mitigate. Finally, our SHAP explanations were computed using KernelExplainer with a limited number of coalition samples for computational tractability, which may introduce estimation noise; this may partly account for the weaker significance of the flip-related overlap difference observed for SHAP relative to LIME.

\section{Conclusion}

This paper presented an empirical study of explanation drift in an ensemble text classifier for extremist content detection, extending the emerging concept of explainability drift \cite{rajhans2026empirical} from structured, numeric security data to unstructured, adversarially-perturbed text. We found that while the ensemble's predictions were largely robust to meaning-preserving adversarial rewording, the local explanations (LIME and SHAP) provided for those predictions were substantially less stable, with average top-5 feature overlap of only 44--47\%. Explanation instability was significantly correlated with confidence drop and, notably, was predicted primarily by text length rather than predicted class once confounding factors were controlled for. These findings suggest that explanation-based trust and auditability mechanisms in defence and security XAI deployments may be systematically less reliable for the short-form textual content that is most characteristic of the social media environments in which extremism detection is deployed. Future work should investigate proportional perturbation budgets, embedding-constrained substitution methods, larger and more diverse extremist-content corpora, and direct analyst-in-the-loop evaluation of the operational impact of explanation instability on triage decisions.

\bibliographystyle{plain}
\bibliography{references}

\end{document}